\documentclass[letterpaper]{article} 
\usepackage[ccby]{aaai2027} 
\usepackage[hyphens]{url} 
\usepackage{graphicx} 
\usepackage{natbib} 
\usepackage{caption} 
\usepackage{amsmath}
\usepackage{amssymb}
\usepackage{booktabs}
\usepackage{multirow}

\title{DualTCVA: Dual-Path Text-Conditioned Visual Adaptation for Multi-Label Zero-Shot Learning}

\author{
    Xiaowen Yan\textsuperscript{\rm 1},
    Xiaohui Zhong\textsuperscript{\rm 1},
    Jiangnan Li\textsuperscript{\rm 1},
    Linqing Huang\textsuperscript{\rm 2},
    Kaixi Wang\textsuperscript{\rm 1},
    Jinfu Fan\textsuperscript{\rm 1}\corresponding
}
\affiliations{
    \textsuperscript{\rm 1}College of Computer Science and Technology,
    Qingdao University, Qingdao, China\\
    \textsuperscript{\rm 2}School of Electronic Information and Electrical Engineering,
    Shanghai Jiao Tong University, Shanghai, China\\
    \{2019203437, zhongxiaohui, lijiangnan, kxwang\}@qdu.edu.cn,\\
    huanglinqing95@gmail.com, fan\_jinfu@163.com
}
\begin{document}
\maketitle

\begin{abstract}
Multi-label zero-shot learning (ML-ZSL) recognizes multiple unseen classes
by transferring knowledge from seen classes. Although CLIP provides strong
open-vocabulary representations, its global image-text alignment may
entangle object evidence with background context and class co-occurrence,
causing absent but contextually related classes to receive high responses.
Existing methods mainly apply polarity-aware textual modeling at the
classifier side or refine features within a shared visual stream, preventing
positive and negative semantics from independently shaping visual
representation formation. We propose DualTCVA, which extends polarity
modeling from classifier-side textual prompting to polarity-specific
intermediate visual adaptation. It maintains two independently parameterized
pathways from textual conditioning through visual encoding. Each pathway learns its own textual context and uses Text-Conditioned Visual
Adapters to condition complete visual token sequences on the current
prediction vocabulary across multiple frozen CLIP Transformer blocks.
Zero-initialized gated residual connections preserve the pretrained
representations at initialization. The pathways remain separate until
class-wise differential scoring, which provides their only task-dependent
coupling and induces opposite-signed score gradients without requiring
pathway-specific supervision.
All pretrained CLIP parameters remain frozen. DualTCVA achieves $86.71\%$
and $54.50\%$ mAP on MS-COCO and NUS-WIDE under ZSL, respectively.
Experiments under GZSL, across different CLIP backbones, and in cross-dataset
transfer settings further demonstrate its robustness and transferability.
\end{abstract}

\section{Introduction}
\label{sec:introduction}

Multi-label zero-shot learning (ML-ZSL) learns from labeled images of seen
classes and recognizes multiple unseen classes at test time. Unlike
single-label ZSL, ML-ZSL must identify several co-occurring objects that may
appear at different locations and scales. Background context and class
co-occurrence further complicate the task, as absent but contextually related
classes may receive high prediction scores
\cite{Fu2015Transductive,lee2018multi,huynh2020shared,
narayan2021Discriminative}.

\begin{figure}[t]
\centering
\includegraphics{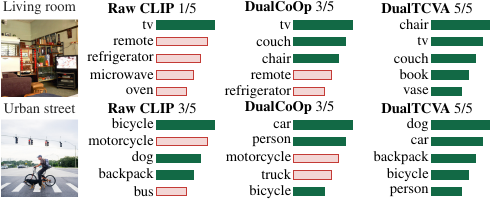}
\caption{
Top-5 ZSL predictions of raw CLIP, DualCoOp, and DualTCVA on two
MS-COCO examples. Green and red denote present and absent unseen classes,
respectively. Correct@5 counts the ground-truth unseen classes among the
top five predictions.
}
\label{fig:motivation}
\end{figure}

Vision-language models such as CLIP
\citep{radford2021learning} align images and text in a shared
embedding space, enabling open-vocabulary classification
and facilitating visual-semantic alignment under ambiguous
label supervision \citep{fan2026plzsl,li2026robust}. Existing
methods exploit textual and visual semantics through learnable textual
contexts \cite{sun2022dualcoop}, foreground or region-level visual modeling
\cite{huynh2020shared,narayan2021Discriminative}, channel-class correlation
modeling \cite{liu20232}, and local-global feature aggregation
\cite{he2023open,liu2025epsilon}. Recent approaches further exploit generated unseen-class images,
external inter-class relations, or cross-label feature sharing
\cite{ZHANG2024112077,liu2025dart,ZHAO2026113393}.

Despite these advances, existing polarity-aware methods typically apply
positive and negative semantics to classifiers constructed over a shared
visual representation, while other adaptation methods refine a common
visual stream. The limitation is therefore not merely insufficiently
localized visual evidence, but that polarity-specific semantics do not
independently participate in representation formation. Once object evidence,
background context, and class co-occurrence become entangled in a shared
visual representation, final-stage discrimination may struggle to distinguish
present classes from plausible but absent ones.

Figure~\ref{fig:motivation} illustrates this issue. Raw CLIP assigns high
ranks to several contextually related but absent classes. DualCoOp improves
the rankings through positive and negative textual prompts but still retains
multiple distractors. In contrast, DualTCVA retrieves all five ground-truth
unseen classes in both examples. This comparison motivates modeling
supporting and competing class responses during visual encoding rather than
only at the final classification stage.

To this end, we propose \textbf{DualTCVA}, a \textbf{Dual-Path
Text-Conditioned Visual Adaptation} framework that extends polarity modeling
from classifier-side prompting to intermediate visual encoding. Independently
learned positive and negative textual contexts condition separate visual
pathways through TCVAs, and the pathways interact only through class-wise
differential scoring. Zero-initialized gates preserve the pretrained
representation at initialization. Only the textual contexts, adapters, and
gates are optimized, while changing the prediction vocabulary enables the
same model to support ZSL and GZSL.

Using only class names, DualTCVA achieves $86.71\%$ and $54.50\%$ ZSL mAP
on MS-COCO and NUS-WIDE, respectively. Further experiments demonstrate
strong GZSL performance, robustness across CLIP backbones, and
cross-dataset transferability.

Our contributions are summarized as follows:

\begin{itemize}

\item We extend polarity modeling from classifier-side textual prompting to
two independently adapted visual pathways that remain separate until
class-wise scoring.

\item We develop a vocabulary-conditioned visual adapter that incorporates
polarity-specific class semantics into complete visual token sequences across
frozen CLIP blocks.

\item We couple the pathways through differential scoring, whose
opposite-signed gradients encourage complementary responses without
pathway-specific targets. Experiments demonstrate strong ZSL and GZSL
performance across datasets, backbones, and transfer settings.

\end{itemize}

\section{Related Work}
\label{sec:related_work}

\subsection{Multi-Label Zero-Shot Learning}
\label{sec:rw_mlzsl}

Early ML-ZSL methods learn mappings or ranking functions between visual
features and semantic spaces defined by word vectors or concept embeddings
\cite{Fu2015Transductive,sandouk2016multi}. To exploit label dependencies,
\citet{lee2018multi} incorporate structured knowledge graphs,
whereas \citet{huynh2020shared} learn shared attention
maps from which individual labels select relevant
foreground features.

Later methods preserve more category-specific visual evidence. \citet{ben2021semantic} represent each image with multiple
principal embeddings, and \citet{narayan2021Discriminative} retain region-level features for local
visual-semantic matching. \citet{liu20232} model channel-class
correlations through grouped features and group-wise attention. Epsilon
\cite{liu2025epsilon} further aggregates local features into semantic
prompts and propagates global information to improve visual-semantic
projection. These methods strengthen spatial and class-specific
visual-semantic matching, but typically derive predictions from a common
visual representation.

\subsection{Vision-Language Models for ML-ZSL}
\label{sec:rw_vlm_mlzsl}

CLIP \citep{radford2021learning} aligns images and text in a shared embedding space, allowing class names or
textual prompts to serve as open-vocabulary classifiers. DualCoOp \cite{sun2022dualcoop} adapts CLIP
to multi-label prediction by learning positive and negative textual
contexts and performing class-specific aggregation over frozen regional
features. MKT \cite{he2023open} combines prompt tuning, multimodal
knowledge distillation, and local-global visual modeling for
open-vocabulary multi-label classification.

Recent methods further strengthen transfer through data generation,
feature refinement, and feature sharing. ZS-MLC
\cite{ZHANG2024112077} generates diverse multi-label images for unseen
classes and uses the synthetic data to construct unseen-class classifiers.
DART \cite{liu2025dart} combines weakly supervised patch refinement with
the transfer of inter-class relations derived from external semantic
knowledge. VPFSS \cite{ZHAO2026113393} extracts local visual tokens and
projects them into a shared feature space, allowing visual cues to be
reused across labels.

DualCoOp applies positive and negative textual contexts to predictions
derived from a shared frozen visual stream. DualTCVA instead uses these
contexts to condition two independent visual pathways that remain separate
until differential scoring, extending polarity modeling from classifier-side
prediction to intermediate visual adaptation.

\begin{figure*}[t]
\centering
\includegraphics[width=\textwidth]{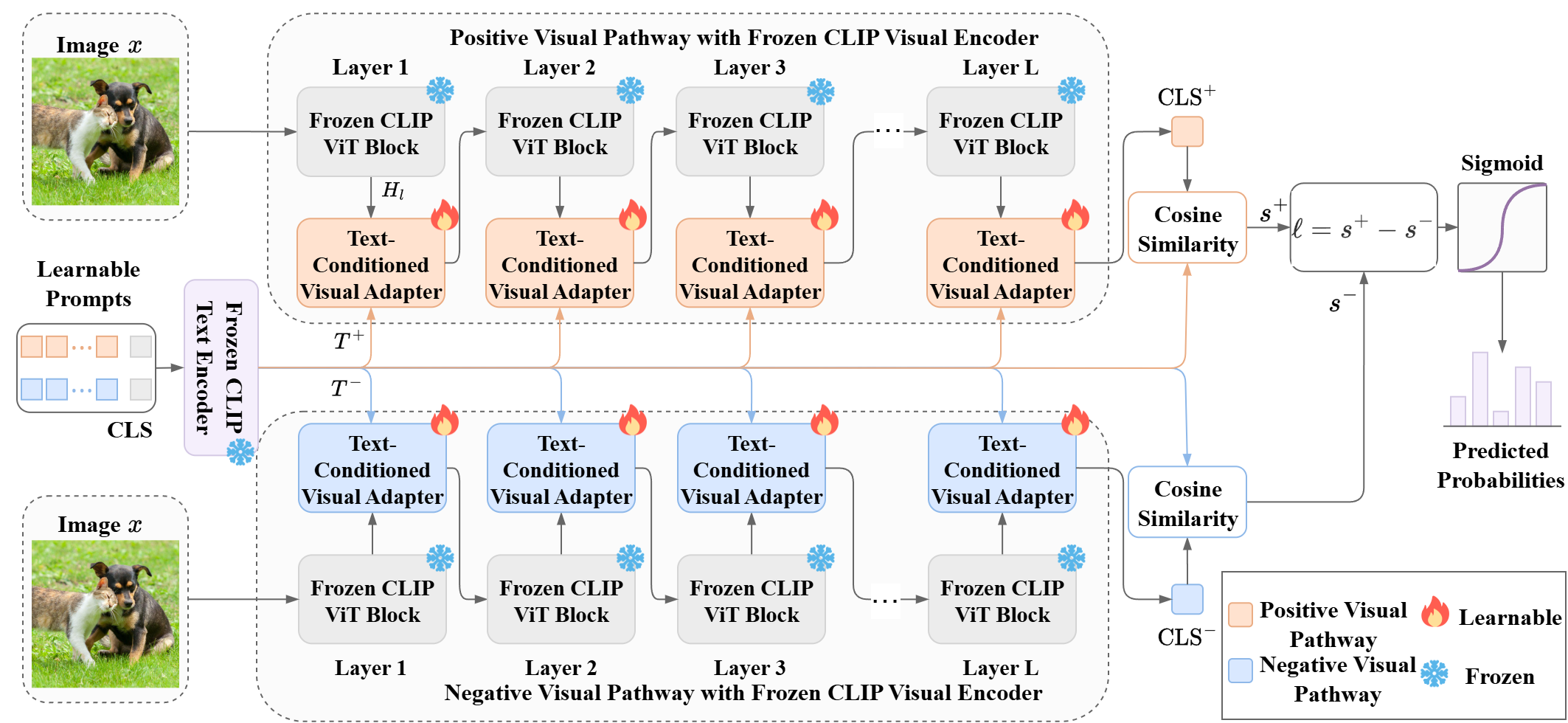}
\caption{
Overview of DualTCVA. Polarity-specific class embeddings condition two
separately executed visual pathways with shared frozen CLIP weights. The
pathways are fused only through class-wise differential scoring. Flame and
snowflake icons denote trainable and frozen components, respectively.
}
\label{fig:dualtcva_overview}
\end{figure*}

\subsection{Prompt and Adapter Tuning of Vision-Language Models}
\label{sec:rw_vlm_adaptation}

Prompt and adapter tuning transfer pretrained vision-language models without
full-model fine-tuning. CoOp \cite{zhou2022learning} learns continuous
textual contexts, while CoCoOp \cite{zhou2022conditional} generates
image-conditioned prompts. CLIP-Adapter \cite{gao2024clip} introduces
residual bottleneck modules to adapt visual or textual features, and
Tip-Adapter \cite{zhang2022tip} constructs a non-parametric cache from
few-shot examples. MaPLe \cite{khattak2023maple} couples visual and textual
prompts across multiple Transformer blocks to improve base-to-novel
generalization.

These methods are primarily designed for single-label or few-shot
recognition. DualTCVA instead conditions complete visual token sequences on polarity-specific class embeddings across multiple frozen Transformer blocks
for multi-label zero-shot prediction.

\begin{figure}[t]
    \centering
    \includegraphics[width=\columnwidth]{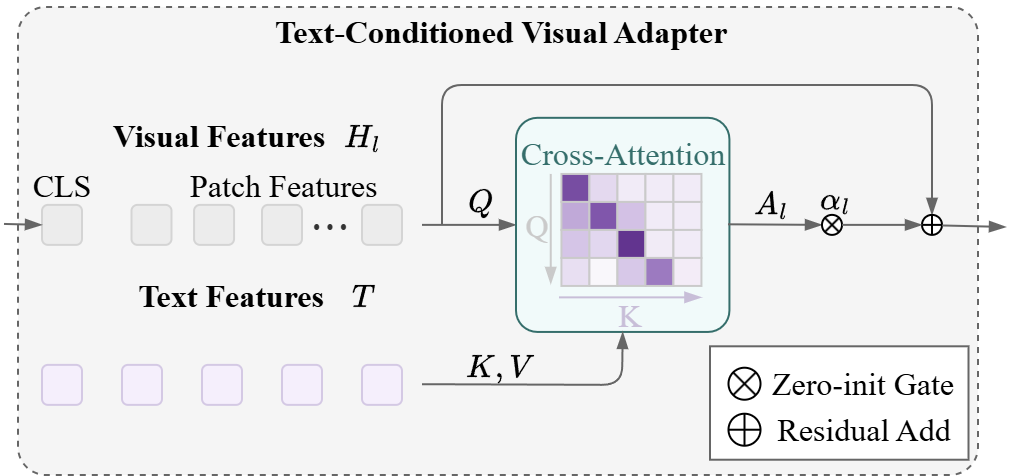}
    \caption{
Text-Conditioned Visual Adapter after the $l$-th frozen visual
Transformer block. Visual tokens attend to polarity-specific class
embeddings, with the semantic residual injected through a
zero-initialized learnable gate.\vspace{-1.5em}}
    \label{fig:tcva_adapter}
\end{figure}

\section{Method}
\label{sec:method}

Figure~\ref{fig:dualtcva_overview} presents the overall architecture of
DualTCVA, and Figure~\ref{fig:tcva_adapter} illustrates the proposed
Text-Conditioned Visual Adapter (TCVA).

\subsection{Overview and Problem Setup}
\label{sec:overview}

Let $\mathcal{C}^{s}$ and $\mathcal{C}^{u}$ denote the disjoint sets of
seen and unseen classes, respectively, where
$\mathcal{C}^{s}\cap\mathcal{C}^{u}=\varnothing$. The training set is
$\mathcal{D}^{s}=\{(\mathbf{x}_{i},\mathbf{y}_{i})\}_{i=1}^{N}$, where
$\mathbf{x}_{i}$ is an image and
$\mathbf{y}_{i}\in\{0,1\}^{|\mathcal{C}^{s}|}$ is its multi-hot label
vector over the seen classes. No labeled image from
$\mathcal{C}^{u}$ is available during training.

Let $\mathcal{V}=\{c_{1},\ldots,c_{M}\}$ denote the prediction
vocabulary, where $M=|\mathcal{V}|$. It is determined by the learning
protocol:
\begin{equation}
\mathcal{V}
=
\begin{cases}
\mathcal{C}^{s},
& \text{during training},\\
\mathcal{C}^{u},
& \text{during ZSL inference},\\
\mathcal{C}^{s}\cup\mathcal{C}^{u},
& \text{during GZSL inference}.
\end{cases}
\label{eq:prediction_vocabulary}
\end{equation}

DualTCVA constructs two pathways indexed by $b\in\{+,-\}$. They process
the same image and share the pretrained weights of the frozen CLIP
encoders, but maintain independent textual contexts, TCVA parameters,
scalar gates, and intermediate visual representations. At selected frozen
visual Transformer blocks, pathway-specific class embeddings condition
the complete visual token sequence through gated semantic residuals. The
two pathways do not exchange intermediate features and are combined only
through class-wise differential scoring. Accordingly, DualTCVA realizes polarity-specific modeling at three stages:
independent textual conditioning, independent intermediate visual
adaptation, and class-wise differential coupling. This design treats
polarity as a principle of representation formation rather than only as a
classifier-side decision mechanism. The prediction vocabulary $\mathcal{V}$ provides the class embeddings for
both intermediate visual conditioning and final classification. Changing
$\mathcal{V}$ therefore applies the same vocabulary-conditioned adaptation
mechanism to ZSL and GZSL.

\subsection{Polarity-Specific Textual Conditioning}
\label{sec:textual_conditioning}

For each pathway $b\in\{+,-\}$, we introduce a learnable class-shared
textual context
$\mathbf{P}^{b}\in\mathbb{R}^{K\times d_t}$, where $K$ is the context
length and $d_t$ is the CLIP text-token dimension. The positive and
negative pathways learn their context parameters independently.

For class $c_m\in\mathcal{V}$, let
$\mathbf{C}_{m}\in\mathbb{R}^{K_m\times d_t}$ contain the frozen CLIP
token embeddings of its class name. Its normalized pathway-specific
embedding is
\begin{equation}
\mathbf{t}_{m}^{b}
=
\operatorname{Norm}
\left[
\mathcal{E}_{t}
\left(
[\mathbf{P}^{b};\mathbf{C}_{m}]
\right)
\right]
\in
\mathbb{R}^{d},
\qquad b\in\{+,-\},
\label{eq:path_text_embedding}
\end{equation}
where $\mathcal{E}_{t}$ denotes the complete frozen CLIP text encoder,
$d$ is the CLIP joint embedding dimension, and
$\operatorname{Norm}(\cdot)$ denotes $\ell_2$ normalization. Standard
CLIP special tokens and padding are omitted for clarity.

We stack all class embeddings in pathway $b$ as
$\mathbf{T}^{b}
=
[\mathbf{t}_{1}^{b},\ldots,\mathbf{t}_{M}^{b}]^{\top}
\in\mathbb{R}^{M\times d}$.
Because the context parameters are shared across class identities, the
learned conditioning mechanism transfers directly from seen to unseen
class names. Independently learned contexts meanwhile provide distinct
semantic conditions for the two visual pathways.

\subsection{Text-Conditioned Visual Adaptation}
\label{sec:text_conditioned_visual_adaptation}

Let $\mathcal{S}\subseteq\{1,\ldots,L\}$ denote the set of frozen visual
Transformer blocks followed by TCVA. Both pathways start from the same
visual token sequence produced by the frozen CLIP visual embedding layer.
We omit the image index in this subsection for clarity.

At the $l$-th visual block, pathway $b$ produces
\begin{equation}
\mathbf{H}_{l}^{b}
=
\mathcal{B}_{l}
\left(
\widehat{\mathbf{H}}_{l-1}^{b}
\right)
\in
\mathbb{R}^{(P+1)\times d_v},
\qquad
b\in\{+,-\},
\label{eq:visual_tokens}
\end{equation}
where $\mathcal{B}_{l}$ is the $l$-th frozen CLIP visual Transformer
block, $P$ is the number of image patches, and $d_v$ is the visual hidden
dimension. The sequence contains one CLS token and $P$ patch tokens.

Object evidence in a multi-label image may be distributed across several
spatial regions, while the CLS token retains complementary global
information. TCVA therefore conditions the complete visual token sequence
rather than either token type alone. Cross-attention facilitates discriminative feature learning
through instance--query interactions
\citep{vaswani2017attention,fan2025kmt,fan2026pmltf}.
In TCVA, visual tokens serve as queries and pathway-specific
class embeddings as keys and values, preserving one
adapted output per visual token.

For $l\in\mathcal{S}$, the multi-head text-conditioned semantic residual
is computed as
\begin{equation}
\begin{aligned}
\mathbf{A}_{l}^{b}
={}&
\operatorname{Concat}_{r=1}^{H_a}
\\[-1mm]
&\quad
\Bigg[
\operatorname{Softmax}
\left(
\frac{
\left(
\mathbf{H}_{l}^{b}\mathbf{W}_{Q}^{l,b,r}
\right)
\left(
\mathbf{T}^{b}\mathbf{W}_{K}^{l,b,r}
\right)^{\top}
}{
\sqrt{d_h}
}
\right)
\\[-1mm]
&\qquad\quad
\left(
\mathbf{T}^{b}\mathbf{W}_{V}^{l,b,r}
\right)
\Bigg]
\mathbf{W}_{O}^{l,b}.
\end{aligned}
\label{eq:tcva}
\end{equation}
where $H_a$ is the number of attention heads and $d_h$ is the head
dimension. The softmax is applied over the $M$ classes for each visual
token, and
$\mathbf{A}_{l}^{b}\in\mathbb{R}^{(P+1)\times d_v}$ has the same shape
as the visual sequence. The cross-attention cost grows linearly with the vocabulary size $M$,
since every visual token attends to all candidate classes.

The semantic residual is introduced through a zero-initialized gated
connection:
\begin{equation}
\widehat{\mathbf{H}}_{l}^{b}
=
\mathbf{H}_{l}^{b}
+
\mathbb{I}[l\in\mathcal{S}]
\alpha_{l}^{b}\mathbf{A}_{l}^{b},
\qquad
\alpha_{l}^{b}\big|_{\mathrm{init}}=0,
\label{eq:gated_residual}
\end{equation}
where $\mathbb{I}[\cdot]$ is the indicator function and
$\alpha_{l}^{b}$ is a learnable scalar gate. When
$l\notin\mathcal{S}$, the block output is forwarded unchanged.

Zero initialization ensures that both pathways preserve the pretrained
CLIP visual representations at the beginning of training. As the gates
depart from zero, pathway-specific class semantics are progressively
introduced at multiple representation levels and propagated by subsequent
frozen self-attention blocks.

\subsection{Differential Scoring with Polarity-Coupled Optimization}
\label{sec:differential_scoring}

The pathways remain independent during visual encoding and are coupled only
through the multi-label objective. After the final visual block, each CLS
token is projected to the CLIP joint embedding space and compared with its
corresponding class embedding:
\begin{align}
\mathbf{z}_{i}^{b}
&=
\operatorname{Norm}
\left[
\mathcal{E}_{v}^{\mathrm{out}}
\left(
\widehat{\mathbf{h}}_{i,L}^{b,\mathrm{cls}}
\right)
\right],
\label{eq:path_visual_embedding}
\\
s_{i,m}^{b}
&=
\gamma
\left(
\mathbf{z}_{i}^{b}
\right)^{\top}
\mathbf{t}_{m}^{b},
\qquad
b\in\{+,-\},
\label{eq:path_score}
\end{align}
where $\mathcal{E}_{v}^{\mathrm{out}}$ is the frozen CLIP visual output
transformation and
$\gamma=\exp(\texttt{logit\_scale})$ is the frozen similarity scale
inherited from pretrained CLIP.

Their class-wise scores are coupled as follows:
\begin{equation}
\ell_{i,m}
=
s_{i,m}^{+}
-
s_{i,m}^{-},
\qquad
p_{i,m}
=
\sigma
\left(
\ell_{i,m}
\right),
\label{eq:differential_score}
\end{equation}
where $\ell_{i,m}$ and $p_{i,m}$ are the final logit and prediction
probability for class $c_m$, respectively.

During training, $\mathcal{V}=\mathcal{C}^{s}$, and the model is
optimized using binary cross-entropy:
\begin{equation}
\begin{aligned}
\mathcal{L}_{\mathrm{BCE}}
={}&
-\frac{1}{N|\mathcal{C}^{s}|}
\sum_{i=1}^{N}
\sum_{m=1}^{|\mathcal{C}^{s}|}
\\
&\quad\times
\Big[
y_{i,m}\log p_{i,m}
+
(1-y_{i,m})\log(1-p_{i,m})
\Big].
\end{aligned}
\label{eq:bce_loss}
\end{equation}

For the image-class loss term $\mathcal{L}_{i,m}$, differential scoring
produces equal-magnitude but opposite-signed gradients:
\begin{equation}
\frac{\partial\mathcal{L}_{i,m}}
{\partial s_{i,m}^{+}}
=
p_{i,m}-y_{i,m},
\qquad
\frac{\partial\mathcal{L}_{i,m}}
{\partial s_{i,m}^{-}}
=
y_{i,m}-p_{i,m}.
\label{eq:opposite_gradients}
\end{equation}

For a positive label, gradient descent increases $s_{i,m}^{+}$ and decreases
$s_{i,m}^{-}$, while the reverse holds for a negative label. These
opposite-signed signals encourage complementary pathway responses without
pathway-specific objectives. Only the textual contexts, TCVA projections, and scalar gates are
optimized, while all pretrained CLIP parameters remain frozen. At
inference, replacing the prediction vocabulary according to
Equation~\ref{eq:prediction_vocabulary} applies the same model to ZSL and
GZSL without additional optimization or calibration.

\begin{table*}[t]
\centering

\begingroup
\fontsize{9pt}{10.2pt}\selectfont
\setlength{\tabcolsep}{2.0pt}
\renewcommand{\arraystretch}{1.03}

\setlength{\aboverulesep}{0pt}
\setlength{\belowrulesep}{0pt}
\setlength{\cmidrulesep}{0pt}

\begin{tabular*}{\textwidth}{
@{\hspace{1pt}\extracolsep{\fill}}
l*{11}{c}
@{\hspace{1pt}}
}

\specialrule{0.9pt}{0pt}{0pt}
\noalign{\vskip 0.7pt}

\multirow{3}{*}{\textbf{Method}}
& \multicolumn{7}{c}{\textbf{NUS-WIDE}}
& \multicolumn{4}{c}{\textbf{MS-COCO}}
\tabularnewline

\noalign{\vskip 0.3pt}
\cmidrule[0.35pt](l{0.5pt}r{0.5pt}){2-8}
\cmidrule[0.35pt](l{0.5pt}r{0.5pt}){9-12}
\noalign{\vskip 0.3pt}

&
\multicolumn{3}{c}{\textbf{Top-3}}
& \multicolumn{3}{c}{\textbf{Top-5}}
& \multirow{2}{*}{\textbf{mAP}}
& \multicolumn{3}{c}{\textbf{Top-3}}
& \multirow{2}{*}{\textbf{mAP}}
\tabularnewline

\noalign{\vskip 0.3pt}
\cmidrule[0.35pt](l{0.5pt}r{0.5pt}){2-4}
\cmidrule[0.35pt](l{0.5pt}r{0.5pt}){5-7}
\cmidrule[0.35pt](l{0.5pt}r{0.5pt}){9-11}
\noalign{\vskip 0.3pt}

&
\textbf{P}
& \textbf{R}
& \textbf{F1}
& \textbf{P}
& \textbf{R}
& \textbf{F1}
&
& \textbf{P}
& \textbf{R}
& \textbf{F1}
&
\tabularnewline

\noalign{\vskip 0.5pt}
\cmidrule[0.35pt](l{1pt}r{1pt}){1-12}
\noalign{\vskip 0.5pt}

\multicolumn{12}{c}{\textbf{ZSL}}
\tabularnewline

\noalign{\vskip 0.5pt}
\cmidrule[0.35pt](l{1pt}r{1pt}){1-12}
\noalign{\vskip 0.5pt}

DualCoOp (Sun et al.\ \citeyear{sun2022dualcoop})
& \underline{37.3}
& 46.2
& 41.3
& 28.7
& 59.3
& 38.7
& 43.6
& 35.3
& 87.6
& 50.3
& 78.1
\tabularnewline[0.6pt]

MKT (He et al.\ \citeyear{he2023open})
& 27.7
& 44.3
& 34.1
& 21.4
& 57.0
& 31.1
& 37.6
& 34.3
& 84.5 
& 48.9 
& --
\tabularnewline[0.6pt]

ZS-MLC (Zhang et al.\ \citeyear{ZHANG2024112077})
& \textbf{40.2}
& \textbf{49.8}
& \textbf{44.5}
& \textbf{30.2}
& \textbf{62.4}
& \textbf{40.7}
& \underline{49.7}
& 36.0
& 89.4
& 51.3
& \underline{83.8}
\tabularnewline[0.6pt]

Epsilon (Liu et al.\ \citeyear{liu2025epsilon})
& 31.1
& 41.7
& 35.6
& 24.9
& 52.7
& 33.8
& 33.2
& --
& --
& --
& --
\tabularnewline[0.6pt]

DART (Liu et al.\ \citeyear{liu2025dart})
& 29.3
& \underline{46.9}
& 36.1
& 22.8
& \underline{60.8}
& 33.2
& 43.9
& \underline{36.6}
& \underline{91.0}
& \underline{52.2}
& --
\tabularnewline[0.6pt]

VPFSS (Zhao et al.\ \citeyear{ZHAO2026113393})
& --
& --
& \underline{41.8}
& --
& --
& \underline{39.8}
& 44.1
& --
& --
& --
& --
\tabularnewline[0.6pt]

\textbf{DualTCVA}
& 37.2
& 46.1
& 41.2
& \underline{28.8}
& 59.5
& 38.8
& \textbf{54.5}
& \textbf{37.6}
& \textbf{93.3}
& \textbf{53.6}
& \textbf{86.7}
\tabularnewline

\noalign{\vskip 0.7pt}
\cmidrule[0.35pt](l{1pt}r{1pt}){1-12}
\noalign{\vskip 0.5pt}

\multicolumn{12}{c}{\textbf{GZSL}}
\tabularnewline

\noalign{\vskip 0.5pt}
\cmidrule[0.35pt](l{1pt}r{1pt}){1-12}
\noalign{\vskip 0.5pt}

DualCoOp (Sun et al.\ \citeyear{sun2022dualcoop})
& 31.9
& 13.9
& 19.4
& 26.2
& 19.1
& 22.1
& 12.0
& 58.4
& 68.1
& 62.9
& 69.3 
\tabularnewline[0.6pt]

MKT (He et al.\ \citeyear{he2023open})
& 35.9
& 15.8
& 22.0
& 29.9
& 22.0
& 25.4
& 18.3
& \underline{68.3} 
& 62.0 
& 65.0 
& --
\tabularnewline[0.6pt]

ZS-MLC (Zhang et al.\ \citeyear{ZHANG2024112077})
& 37.1
& 16.2
& 22.6
& 30.8
& \underline{22.5}
& 26.0
& 15.8
& 59.2
& \underline{69.1}
& 63.8
& \underline{72.7}
\tabularnewline[0.6pt]

Epsilon (Liu et al.\ \citeyear{liu2025epsilon})
& 32.8
& 13.1
& 18.7
& 28.1
& 18.8
& 22.5
& 14.7
& --
& --
& --
& --
\tabularnewline[0.6pt]

DART (Liu et al.\ \citeyear{liu2025dart})
& \textbf{39.0}
& \textbf{17.2}
& \textbf{23.8}
& \textbf{32.2}
& \textbf{23.6}
& \textbf{27.3}
& \underline{22.2}
& \textbf{71.2}
& 64.7
& \textbf{67.8}
& --
\tabularnewline[0.6pt]

VPFSS (Zhao et al.\ \citeyear{ZHAO2026113393})
& --
& --
& \underline{22.7}
& --
& --
& --
& \underline{20.5}
& --
& --
& --
& --
\tabularnewline[0.6pt]

\textbf{DualTCVA}
& \underline{37.1}
& \underline{16.2}
& 22.6
& \underline{30.9}
& 22.5
& \underline{26.0}
& \textbf{23.3}
& 61.0
& \textbf{71.2}
& \underline{65.7}
& \textbf{79.5}
\tabularnewline

\noalign{\vskip 0.7pt}
\specialrule{0.9pt}{0pt}{0pt}

\end{tabular*}
\endgroup

\caption{
ZSL and GZSL performance comparison on NUS-WIDE and MS-COCO.
All results are reported in percentage. Bold and underlined values denote the best and second-best reported
results, respectively.
}
\label{tab:main_comparison}

\end{table*}

\begin{table}[t]
\centering

\begingroup
\fontsize{9pt}{10.5pt}\selectfont
\setlength{\tabcolsep}{4.0pt}
\renewcommand{\arraystretch}{1.08}

\setlength{\aboverulesep}{0pt}
\setlength{\belowrulesep}{0pt}
\setlength{\cmidrulesep}{0pt}

\begin{tabular*}{\columnwidth}{
@{\hspace{1pt}}
@{\extracolsep{\fill}}
lcc
@{\hspace{1pt}}
}

\specialrule{0.9pt}{0pt}{0pt}
\noalign{\vskip 1.0pt}

\textbf{Configuration}
& \textbf{mAP}
& \textbf{F1@3}
\tabularnewline

\noalign{\vskip 0.8pt}
\cmidrule[0.35pt](l{1pt}r{1pt}){1-3}
\noalign{\vskip 0.8pt}

Raw CLIP
& 74.70
& 46.84
\tabularnewline[0.6pt]

Single-path TCVA
& 83.55
& 51.28
\tabularnewline[0.6pt]

Two-path additive fusion
& 85.87
& 51.59
\tabularnewline[0.6pt]

Dual-path TCVA w/o context learning
& \underline{85.99}
& \underline{52.40}
\tabularnewline

\noalign{\vskip 1.0pt}

\textbf{DualTCVA (full)}
& \textbf{86.71}
& \textbf{53.56}
\tabularnewline

\noalign{\vskip 1.0pt}
\specialrule{0.9pt}{0pt}{0pt}

\end{tabular*}
\endgroup

\caption{
Component ablation on MS-COCO ZSL with ViT-B/16. The two-path additive fusion baseline retains two independently parameterized TCVA pathways but sums their pre-sigmoid class scores instead of using polarity-specific differential scoring.\vspace{-5pt}
}
\label{tab:component_ablation}
\end{table}

\begin{table}[t]
\centering

\begingroup
\fontsize{9pt}{10.5pt}\selectfont
\setlength{\tabcolsep}{4.0pt}
\renewcommand{\arraystretch}{1.08}

\setlength{\aboverulesep}{0pt}
\setlength{\belowrulesep}{0pt}
\setlength{\cmidrulesep}{0pt}

\begin{tabular*}{\columnwidth}{
@{\hspace{1pt}}
@{\extracolsep{\fill}}
lcc
@{\hspace{1pt}}
}

\specialrule{0.9pt}{0pt}{0pt}
\noalign{\vskip 1.0pt}

\textbf{Inference Intervention}
& \textbf{mAP}
& \textbf{F1@3}
\\

\noalign{\vskip 0.8pt}
\cmidrule[0.35pt](l{1pt}r{1pt}){1-3}
\noalign{\vskip 0.8pt}

Positive TCVA disabled
& 81.37
& 50.13
\\

Negative TCVA disabled
& 84.63
& 53.42
\\

Both TCVAs disabled
& 82.23
& 50.30
\\

Positive/negative texts swapped
& 3.84
& 0.07
\\

\addlinespace[1.0pt]

\textbf{Full DualTCVA}
& \textbf{86.71}
& \textbf{53.56}
\\

\noalign{\vskip 1.0pt}
\specialrule{0.9pt}{0pt}{0pt}

\end{tabular*}
\endgroup

\caption{
Inference-time pathway interventions on MS-COCO ZSL with ViT-B/16.
}
\label{tab:pathway_intervention}

\end{table}

\begin{table}[h]
\centering

\begingroup
\fontsize{9pt}{10.5pt}\selectfont
\setlength{\tabcolsep}{3.0pt}
\renewcommand{\arraystretch}{1.41}

\setlength{\aboverulesep}{0pt}
\setlength{\belowrulesep}{0pt}
\setlength{\cmidrulesep}{0pt}

\begin{tabular*}{\columnwidth}{
@{\hspace{1pt}}
@{\extracolsep{\fill}}
llccc
@{\hspace{1pt}}
}

\specialrule{0.9pt}{0pt}{0pt}
\noalign{\vskip 1.2pt}

\textbf{Target}
& \textbf{Source}
& \textbf{mAP}
& \textbf{F1@3}
& \textbf{F1@5}
\\

\noalign{\vskip 1.0pt}
\cmidrule[0.35pt](l{1pt}r{1pt}){1-5}
\noalign{\vskip 1.0pt}

\multirow{4}{*}{MS-COCO}
& Raw CLIP
& 74.70
& 46.84
& --
\\

& NUS-WIDE
& 80.34
& 47.67
& --
\\

& ImageNet-ReaL
& \underline{82.93}
& \underline{48.95}
& --
\\

& MS-COCO
& \textbf{86.71}
& \textbf{53.56}
& --
\\

\noalign{\vskip 1.0pt}
\cmidrule[0.35pt](l{1pt}r{1pt}){1-5}
\noalign{\vskip 1.0pt}

\multirow{4}{*}{NUS-WIDE}
& Raw CLIP
& 45.20
& 36.83
& 33.44
\\

& MS-COCO
& 47.94
& \textbf{41.80}
& \underline{37.36}
\\

& ImageNet-ReaL
& \underline{51.22}
& 38.54
& 36.07
\\

& NUS-WIDE
& \textbf{54.50}
& \underline{41.17}
& \textbf{38.79}
\\

\noalign{\vskip 1.2pt}
\specialrule{0.9pt}{0pt}{0pt}

\end{tabular*}
\endgroup

\caption{
Cross-dataset transfer results on MS-COCO and NUS-WIDE. All source-target overlapping categories are excluded from the target prediction vocabulary and metric computation.
}
\label{tab:cross_dataset_transfer}
\vspace{-15pt}

\end{table}

\begin{figure*}[h]
    \centering
    \includegraphics{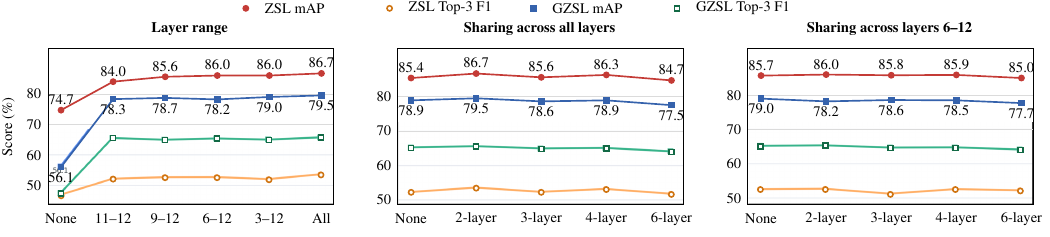}
    \caption{
Effect of TCVA insertion range and parameter sharing on MS-COCO under
ZSL and GZSL with ViT-B/16.
}
    \label{fig:layer_sharing_ablation}
\end{figure*}

\begin{figure*}[h]
    \centering
    \includegraphics{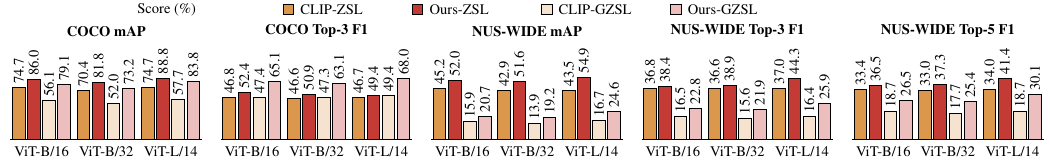}
    \caption{
Backbone comparison of raw CLIP and DualTCVA on MS-COCO and NUS-WIDE.
}
    \label{fig:backbone_analysis}
\end{figure*}

\begin{figure*}[t]
    \centering
    \includegraphics{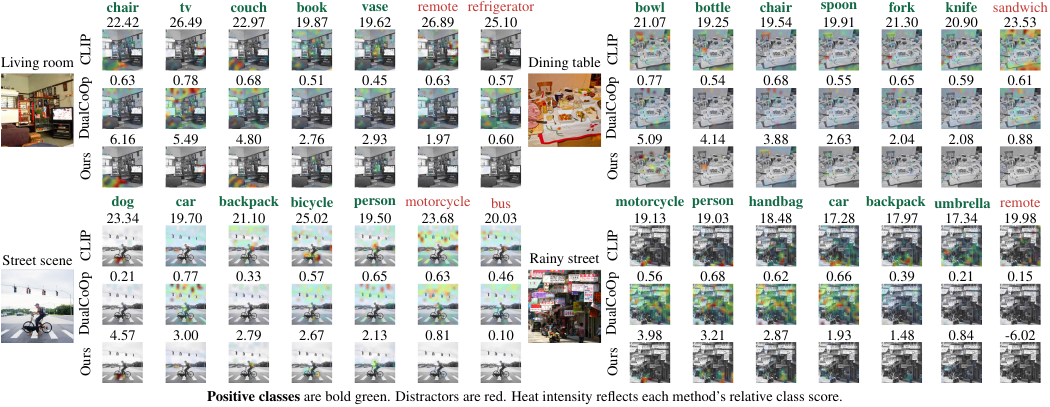}
    \caption{
Class-conditioned response maps of raw CLIP, DualCoOp, and DualTCVA.
}
    \label{fig:class_conditioned_responses}
\end{figure*}

\begin{figure*}[t]
    \centering
    \includegraphics{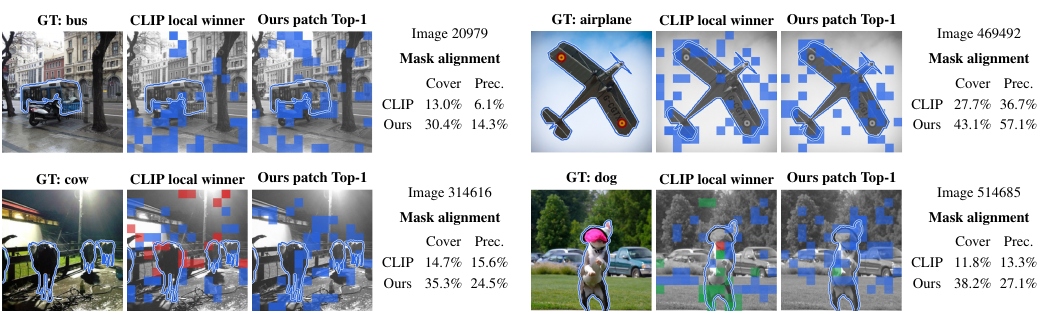}
    \caption{
Mask-aligned patch assignment comparison between raw CLIP and DualTCVA.
}
    \label{fig:mask_aligned_patch_assignment}
\end{figure*}

\section{Experiments}

\subsection{Experimental Setup}
\label{sec:experimental_setup}

We evaluate DualTCVA on MS-COCO
\cite{DBLP:journals/corr/LinMBHPRDZ14} and NUS-WIDE
\cite{chua2009nus}, following the class partitions and annotations
released with DualCoOp \cite{sun2022dualcoop}. MS-COCO contains 48 seen
and 17 unseen classes, while NUS-WIDE uses 925 Flickr tags as seen
classes and 81 human-annotated concepts as unseen classes. ZSL evaluates
only unseen classes, whereas GZSL uses the joint seen-unseen vocabulary.
Following prior work \cite{sun2022dualcoop}, we report P@3, R@3, F1@3,
and mAP on both datasets, together with P@5, R@5, and F1@5 on NUS-WIDE.
All metrics are reported in percentage. 

We use CLIP ViT-B/16 \cite{radford2021learning} as the default backbone
and additionally evaluate ViT-B/32 and ViT-L/14. Images are processed at
$224\times224$ using standard CLIP preprocessing. We set the textual context length to $K=8$, and each TCVA uses eight
attention heads. TCVA is inserted after
every frozen visual Transformer block, with every pair of consecutive
insertion positions sharing parameters within each pathway. The positive
and negative pathways remain independently parameterized. Only the textual contexts, TCVA parameters, and scalar
gates are optimized using AdamW \citep{loshchilov2019decoupled}
with a batch size of 32, a learning rate of $10^{-4}$,
and a weight decay of $10^{-4}$. Training lasts one epoch on NUS-WIDE and two epochs on MS-COCO. The
final-epoch checkpoint is used for evaluation. All other hyperparameters
are shared across the two datasets. No unseen-class annotations are used for model optimization or checkpoint selection. The TCVA insertion range and parameter-sharing strategy are selected according to the ZSL and GZSL results reported in Figure 4. All reported DualTCVA results are averaged over three random seeds using
\looseness=2 one NVIDIA GeForce RTX~4090~GPU.

\looseness=1 Frozen CLIP baselines in the ablation, backbone, transfer, and efficiency
analyses are evaluated locally using the same preprocessing and metric
implementation as DualTCVA. Other baseline results are taken from the
original papers or official supplementary materials. The MS-COCO mAP
result of DualCoOp is taken from \citet{ZHANG2024112077}. Additional
implementation, evaluation, and random-seed details are provided in the
\mbox{supplementary material}.

\subsection{Comparison with State-of-the-Art Methods}
\label{sec:main_results}

As shown in Table~\ref{tab:main_comparison}, DualTCVA achieves the highest
ZSL mAP among the compared methods on both datasets, reaching $54.50\%$ on
NUS-WIDE and $86.71\%$ on MS-COCO. These results exceed the strongest
competing results by $4.80$ and $2.91$ percentage points, respectively.
DualTCVA also achieves the best P@3, R@3, and F1@3 on MS-COCO. Under GZSL, DualTCVA obtains the highest mAP on both NUS-WIDE and MS-COCO,
reaching $23.25\%$ and $79.49\%$, respectively. On MS-COCO, it further
achieves the best R@3 and second-best F1@3. On NUS-WIDE, DualTCVA obtains
the second-best P@3, R@3, P@5, and F1@5, although DART remains stronger on
most Top-$K$ metrics. This difference suggests that DualTCVA improves global
class ranking, whereas optimizing the top few predictions over the joint
seen-unseen vocabulary remains challenging. Overall, the results are consistent with the design of DualTCVA:
pathway-specific visual adaptation strengthens class-relevant evidence,
while differential scoring suppresses competing responses. Moreover, DualTCVA relies only on class names, whereas several compared
methods use generated images or additional semantic relations.

\subsection{Ablation Studies and Further Analysis}
\label{sec:ablation}

\paragraph{Component analysis.}
Single-path TCVA improves raw CLIP by 8.85 mAP and 4.44 F1@3 points (Table~\ref{tab:component_ablation}). To isolate polarity-specific coupling from added capacity, we compare DualTCVA with a computation-matched baseline that sums the scores of two independently parameterized pathways. With the same per-path gradient magnitude, differential scoring improves mAP and F1@3 by 0.84 and 1.97 points, respectively.

\paragraph{Effect of insertion range and parameter sharing.}
Figure~\ref{fig:layer_sharing_ablation} shows that inserting TCVA into the
last two ViT-B/16 blocks already improves ZSL and GZSL, while extending it
to more blocks yields diminishing gains. Sharing parameters across two or
four consecutive blocks remains effective, whereas six-block sharing
degrades performance. We therefore use all-block insertion with two-block
sharing, which achieves the best GZSL mAP and competitive ZSL performance.

\paragraph{Pathway intervention analysis.}
We apply all interventions to the same jointly trained model without
retraining. Disabling a TCVA sets its residual gates to zero, whereas text
swapping exchanges the positive and negative class embeddings while
keeping the pathway parameters and subtraction order fixed. As shown in
Table~\ref{tab:pathway_intervention}, disabling the positive or negative
TCVA reduces mAP by $5.34$ and $2.08$ points, respectively, confirming
that both pathway-specific adaptations contribute to performance.
Disabling both TCVAs also causes substantial degradation. Its slightly
higher result than disabling only the positive TCVA suggests a non-additive
interaction between the two pathways under differential scoring. Swapping
the textual conditions collapses performance, demonstrating their
polarity-specific alignment with the corresponding visual pathways.

\paragraph{Effect of CLIP backbones.}
Figure~\ref{fig:backbone_analysis} shows that DualTCVA
consistently outperforms raw CLIP across ViT-B/16,
ViT-B/32, and ViT-L/14 on both datasets under ZSL and GZSL,
with substantial gains even in the more challenging GZSL
setting. ViT-L/14 achieves the strongest results on most
metrics, while consistent improvements across backbones
demonstrate the generality of the proposed adaptation.

\paragraph{Cross-dataset transferability.}
Table~\ref{tab:cross_dataset_transfer} evaluates direct transfer without
target-domain images or annotations. Adaptation on NUS-WIDE and
ImageNet-ReaL improves MS-COCO mAP by $5.64$ and $8.23$ points,
respectively. Adaptation on MS-COCO improves NUS-WIDE mAP, F1@3, and
F1@5 by $2.74$, $4.97$, and $3.92$ points. Although in-domain adaptation
remains strongest in mAP, these gains demonstrate transferable
visual-semantic correspondence.

\subsection{Qualitative Analysis}
\label{sec:qualitative}

\paragraph{Class-conditioned response maps.}
Figure~\ref{fig:class_conditioned_responses} compares Grad-CAM \citep{selvaraju2017grad} response maps of raw CLIP,
DualCoOp, and DualTCVA. The supplement details map construction and mask-aligned metrics. Raw CLIP often exhibits diffuse activations
over contextual regions and assigns high ranks to semantically related but
absent classes. DualCoOp suppresses some distractors but retains several
broad contextual responses. In contrast, DualTCVA produces more localized
activations around class-relevant objects and better distinguishes multiple
co-occurring foreground categories. These observations suggest that
text-conditioned visual adaptation strengthens class-relevant evidence while
reducing contextual interference.

\paragraph{Mask-aligned patch assignment.}
Figure~\ref{fig:mask_aligned_patch_assignment} presents four selected
examples to illustrate the spatial behavior of the learned responses.
For these examples, the average coverage increases from $16.8\%$ for
raw CLIP to $36.8\%$ for DualTCVA, while the average precision increases
from $17.9\%$ to $30.8\%$. The visualizations show that DualTCVA can
assign more target-class patches within the corresponding object masks
for particular image-class pairs. These case-level observations are
intended as qualitative illustrations rather than a dataset-wide
localization evaluation.

\section{Conclusion}
We proposed DualTCVA, which independently adapts two
visual pathways through polarity-specific textual
conditioning and couples them via class-wise differential
scoring without pathway-specific supervision. Experiments
demonstrate strong ZSL and GZSL performance, backbone
robustness, and cross-dataset transferability. Future work
will focus on inference efficiency and vocabulary scalability.

\section*{Acknowledgments}
This work was supported by the National Natural Science
Foundation of China (Grant No. 62401309), the China
Postdoctoral Science Foundation (Grant No. 2025M771692),
the Shandong Provincial Natural Science Foundation General
Project (Grant No. ZR2026MS1065), and the Shandong Provincial
Natural Science Foundation Youth Project (Grant No. ZR2024QF119).

\bibliography{aaai2027}
\end{document}